\documentclass[10pt,twocolumn,letterpaper]{article}
\ifdefined\pdfsuppressptexinfo\pdfsuppressptexinfo=-1\fi
\PassOptionsToPackage{table}{xcolor}
\usepackage[pagenumbers]{cvpr}
\usepackage{multirow,array,pifont}
\definecolor{cvprblue}{rgb}{0.21,0.49,0.74}
\usepackage[pagebackref,breaklinks,colorlinks,allcolors=cvprblue]{hyperref}

\title{Blind Drift: Visual Token Compression Pushes Video-LLMs\\Toward Answering Without Seeing}
\author{%
  Kanghee Lee\textsuperscript{1}\quad
  JaeHyeong Bae\textsuperscript{1}\quad
  Seungmin Park\textsuperscript{2}\quad
  Seungjin Jung\textsuperscript{2,\hyperlink{corresponding}{\textcolor{black}{\textdagger}}}\quad
  Jongwon Choi\textsuperscript{1,2,3,\hyperlink{corresponding}{\textcolor{black}{\textdagger}}}\\[3pt]
  {\normalsize \textsuperscript{1}AI Imaging, Department of Advanced Imaging, GSAIM, Chung-Ang University, Republic of Korea}\\[-2pt]
  {\normalsize \textsuperscript{2}Department of Artificial Intelligence, Chung-Ang University, Republic of Korea}\\[-2pt]
  {\normalsize \textsuperscript{3}Graduate School of Virtual Convergence, Chung-Ang University, Republic of Korea}\\[-2pt]
  {\normalsize\ttfamily\hypersetup{urlcolor=black}%
    \{\href{mailto:leekh@vilab.cau.ac.kr}{leekh},%
    \href{mailto:bjhfirst@vilab.cau.ac.kr}{bjhfirst},%
    \href{mailto:seungmin0503@vilab.cau.ac.kr}{seungmin0503},%
    \href{mailto:sjjung@vilab.cau.ac.kr}{sjjung}\}@vilab.cau.ac.kr%
    \quad\href{mailto:choijw@cau.ac.kr}{choijw@cau.ac.kr}}
}

\makeatletter
\patchcmd{\@maketitle}{\vskip .375in}{\vskip\dimexpr.375in-12pt\relax}{}{}
\patchcmd{\@maketitle}{\vspace*{24pt}}{\vspace*{11pt}}{}{}
\patchcmd{\@maketitle}{\vspace*{12pt}}{\vspace*{0pt}}{}{}
\patchcmd{\abstract}{\vspace*{12pt}}{\vspace*{6pt}}{}{}
\patchcmd{\endabstract}{\vspace*{12pt}}{\vspace*{0pt}}{}{}
\makeatother

\hypersetup{pdfauthor={Kanghee Lee, JaeHyeong Bae, Seungmin Park, Seungjin Jung, Jongwon Choi}}
\hypersetup{pdftitle={Blind Drift: Visual Token Compression Pushes Video-LLMs Toward Answering Without Seeing}}

\begin{document}
\lefthyphenmin=2
\righthyphenmin=3
\maketitle
\begingroup
  \renewcommand{\thefootnote}{\fnsymbol{footnote}}
  \footnotetext[2]{\hypertarget{corresponding}{Corresponding authors.}}
\endgroup
\pdfbookmark[0]{Main Paper}{paper}
\begin{abstract}
Visual token compression makes video understanding more efficient by removing redundant visual tokens, but the overall accuracy typically reported in prior work reveals little about how much the model’s answers still rely on visual evidence. We find that compression tends to narrow the gap in predictions and representations between a model given video and \textbf{Blind}, which is the same model evaluated without video, and call this tendency \textbf{Blind Drift}.
With Blind Drift, overall accuracy can stay roughly the same as the compressed model gains correct answers from Blind and loses correct answers that video helped produce.
To mitigate the issue, we propose \textbf{V-Sense}, a \textbf{V}isual \textbf{Sen}sitivity-aware \textbf{se}lector that retains the visual tokens important to the model's prediction before compression.
V-Sense uses the full model's own answer to compute gradients, and distills these gradients with respect to per-token attention biases into a lightweight question-aware selector that runs ahead of the frozen Video-LLM.
To evaluate how well compression preserves the meaningful visual tokens, we introduce \textbf{MustSee}, a benchmark built from existing video question-answer (QA) sets by keeping only the questions for which a model needs video to answer correctly.
On both Qwen2.5-VL-7B and LLaVA-Video-7B, V-Sense achieves state-of-the-art performance at the same token budgets across various video QA and temporal grounding benchmarks, and outperforms the strongest prior method by more than 4\% on MustSee.

\end{abstract}

\begin{figure}[t]
    \centering
    \includegraphics[width=\linewidth]{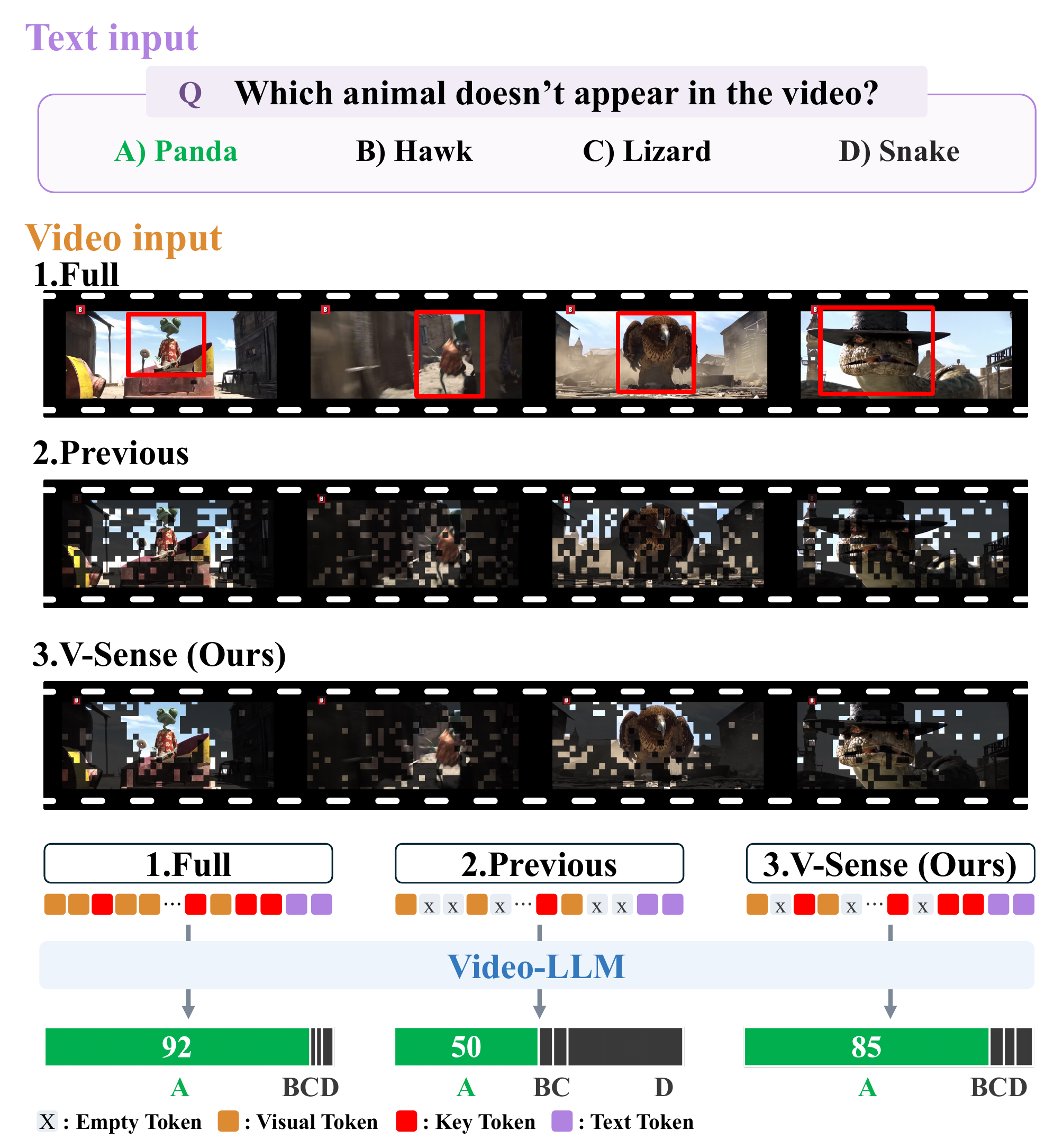}

    \caption{
    \textbf{Correct without key tokens}. An existing compressor answers correctly even after discarding the key visual tokens, whereas V-Sense (Ours) answers correctly while keeping them.
    }
    \label{fig:teaser}
\vspace{-5mm}
\end{figure}

\section{Introduction}
\label{sec:introduction}

Video large language models (Video-LLMs) incur substantial computational costs when processing long visual token sequences to capture spatiotemporal information~\cite{llavaonevision,llavavideo,qwen25vl,videollama3,internvl3}. Visual token compression reduces these costs by removing redundant tokens while aiming to preserve the evidence needed to answer a question~\cite{visionzip,divprune,dycoke,prunevid,framefusion}. Recent methods retain over 90\% of the accuracy achieved with all visual tokens while retaining only 10\% of the tokens~\cite{fastvid,holitom,flashvid}.

Existing token selection criteria estimate token importance indirectly. Methods operating before the LLM prune or merge tokens based on spatiotemporal redundancy or visual saliency~\cite{fastvid,flashvid,unicomp,ottvid,visionzip,dycoke}, while methods operating within the LLM rank visual tokens by the attention they receive from text tokens~\cite{fastv,sparsevlm,pyramiddrop}. Redundancy and saliency scores are largely insensitive to the question~\cite{cdpruner,quota}, while attention scores are affected by attention sinks and positional bias~\cite{streamingllm,visualsink,stop,feather}. Learned selectors face a related limitation. Training for answer correctness through cross-entropy or reinforcement learning~\cite{atpllava,cacovid,score} can reward correct answers even when the visual evidence underlying the full-video prediction is not preserved.

Accuracy alone is insufficient to determine whether compression preserves \emph{visual contribution}, defined as the influence of visual evidence on the model's representations and predictions. A compressed model can reproduce the uncompressed model's correct answer even after discarding visual tokens that supported the original prediction. Fig.~\ref{fig:teaser} illustrates this discrepancy by comparing the visual evidence retained by an existing compression method and by our method. We refer to the model evaluated with all visual tokens as \textbf{Full} and to the same model evaluated without video input as \textbf{Blind}.

\begin{figure}[t]
    \centering
    \includegraphics[width=\linewidth]{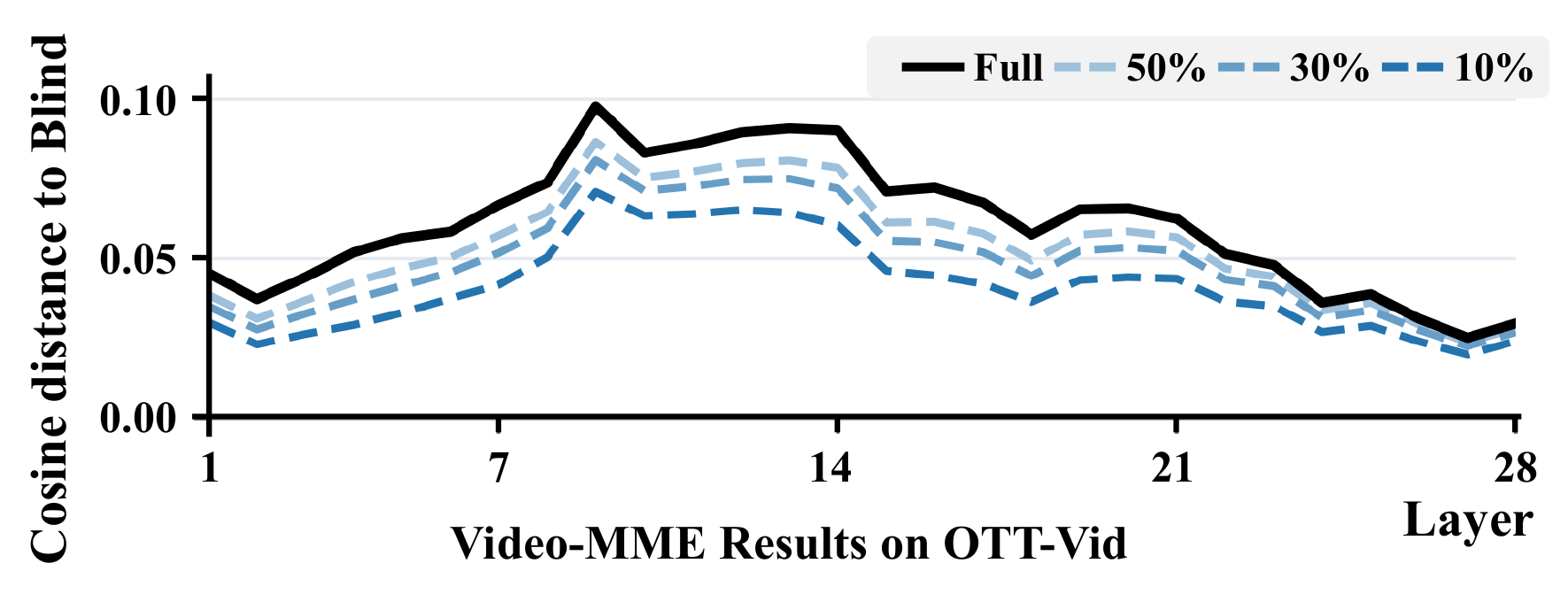}
    \vspace{-4mm}
    \caption{
    \textbf{Representations drift toward Blind.} Representation distinction~\cite{coe} shrinks at every layer as compression keeps fewer tokens.}
    \label{fig:teaser_b}
    \vspace{-4mm}
\end{figure}

\begin{figure}[t]
    \centering
    \includegraphics[
        width=\linewidth
    ]{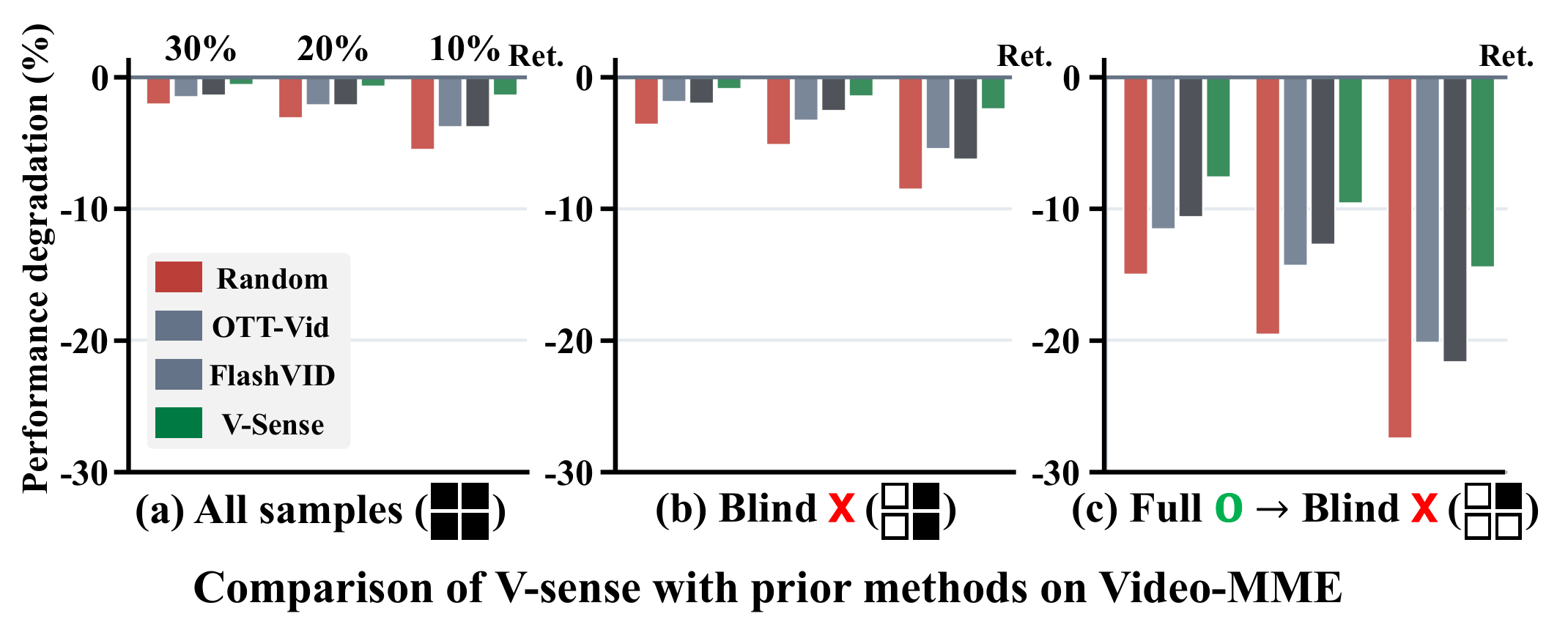}
    \vspace{-4mm}
    \caption{
    \textbf{Revealing the loss of visual corrections}. Degradation gaps grow sharply on Full~\textcolor[HTML]{00B050}{\textbf{O}} $\rightarrow$ Blind~\textcolor[HTML]{FF0000}{X}.}
    \label{fig:teaser_c}
\vspace{-4mm}
\end{figure}

We find that visual token compression tends to shift the model's predictions and hidden representations from Full toward Blind, a phenomenon we call \textbf{Blind Drift}. At every layer, the compressed model's hidden representations move closer to Blind's as fewer visual tokens are retained (Fig.~\ref{fig:teaser_b}). Overall accuracy can remain nearly unchanged when gains of questions (\textbf{Blind} answers correctly) conceal losses of questions (\textbf{Full} answer correctly). Across the tested retention ratios, overall accuracy drops only modestly and differs little across methods, including random token selection (Fig.~\ref{fig:teaser_c}-(a)). The accuracy gaps between methods widen on questions Blind answers incorrectly (Fig.~\ref{fig:teaser_c}-(b)) and widen further on the subset Full answers correctly (Fig.~\ref{fig:teaser_c}-(c)).

To mitigate Blind Drift, we propose \textbf{V-Sense}, a \textbf{V}isual \textbf{Sen}sitivity-aware \textbf{se}lector that keeps the tokens on which the full-video prediction depends.
For each token, we compute the gradient of the log-likelihood of the full model's own answer with respect to the token's attention bias and use the gradient magnitude as the sensitivity target.
The computation of gradients requires only one backward pass per training question, with the full model's own answer providing supervision.
V-Sense predicts the sensitivity from the video and the question with a lightweight module warm-started from the first four decoder layers of the Video-LLM.
At inference, the selector requires neither gradients nor attention maps, and costs less than 1\% of the full model's prefill FLOPs.

To focus evaluation on questions where video helps a reference model answer correctly, we further introduce \textbf{MustSee}, a benchmark built from existing video QA datasets.
MustSee retains only questions that a proprietary MLLM answers incorrectly from the text alone but correctly when the video is provided. At 10\% retention, V-Sense with Qwen2.5-VL-7B outperforms the strongest prior method on MustSee by up to 4.4\%. On standard video QA and temporal grounding benchmarks, V-Sense matches or even exceeds the performance of the strongest prior methods at matched token budgets.

To the best of our knowledge, this is the first work to systematically study how visual token compression shifts a Video-LLM's predictions toward those obtained without video input. Our contributions are summarized as follows:
\begin{itemize}
\item We identify \textbf{Blind Drift}, a compression-induced shift in both the representations and predictions of a Video-LLM toward those of the same model without video input, and show that overall accuracy can conceal the resulting loss of visual corrections.
\item We propose \textbf{V-Sense}, a lightweight selector that learns label-free visual sensitivity from the full model and retains tokens that support the full model's prediction, adding less than 1\% of the full model's prefill FLOPs.
\item We introduce \textbf{MustSee}, a benchmark focused on questions that a reference model answers correctly with video and incorrectly from text alone. V-Sense outperforms prior methods on MustSee across all evaluated settings and also performs strongly on standard video understanding benchmarks.
\end{itemize}

\section{Related Work}
\label{sec:related_work}

\begin{figure*}[t]
    \centering

    \centering
    \includegraphics[width=\linewidth]{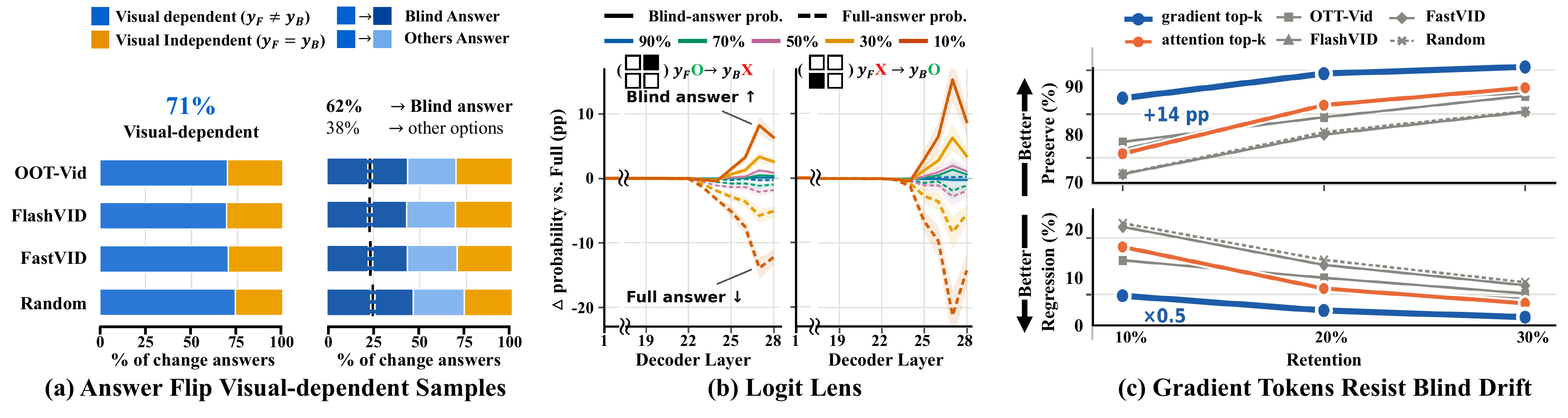}
    \vspace{-4mm}
    \caption{
        \textbf{Preliminary analysis on Video-MME}.
        (a) Composition of the answers flipped by compression. Most changed answers on visual-dependent questions revert to $y_B$. (b) Logit-lens change in the probabilities of $y_B$ (solid) and $y_F$ (dashed) at each decoder layer under OTT-Vid~\cite{ottvid}, relative to Full. (c) Full preservation ($y_S{=}y_F$) and
        Blind regression ($y_S{=}y_B$) on visual-dependent questions. }
    \label{fig:prelim}
\vspace{-4mm}
\end{figure*}

\subsection{Training-Free Visual Token Compression}
Pre-LLM compression reduces visual tokens before they enter the LLM.
Common criteria include visual saliency estimated from vision-encoder attention~\cite{visionzip,flashvid}, spatiotemporal redundancy within temporal segments~\cite{fastvid,holitom}, optimal transport between neighboring frames~\cite{ottvid}, and informational uniqueness~\cite{unicomp}.

Inner-LLM compression uses text-to-visual attention to guide token reduction, either at an early layer~\cite{fastv}, with text guidance~\cite{sparsevlm}, or progressively across layers~\cite{pyramiddrop}.
Hybrid frameworks combine pre-LLM compression with further token reduction inside the LLM~\cite{holitom,flashvid}.

These methods are commonly evaluated by accuracy at a given token budget, although correct answers can also reflect reliance on language priors~\cite{vqacp,coe}.

COAST~\cite{coast} proposes a remedy for pruning-induced loss of visual grounding, but does not directly evaluate whether it reduces shifts toward the same model's text-only predictions and representations.
PAA-Bench~\cite{paabench} diagnoses the influence of language priors on pruning evaluation without introducing a token-selection method to mitigate such shifts.
We explicitly quantify Blind Drift and demonstrate that visual-sensitivity supervision reduces it.

\subsection{Learning-Based Token Selection}
Reinforcement learning has improved temporal reasoning in Video-LLMs~\cite{videor1} and has been used to train token selectors with task feedback~\cite{cacovid,score}.
These methods assign feedback to sampled token subsets, learning the contribution of individual tokens through repeated evaluations of compressed inputs.
V-Sense instead precomputes a sensitivity target for every visual token from the frozen model's own prediction and trains its selector by distillation, without repeated subset evaluation during selector training.
Other approaches use a reference for model adaptation or analysis.
TBD~\cite{tbd} trains LoRA adapters to align a Video-LLM operating on compressed tokens with its full-token counterpart, while Chain-of-Embedding~\cite{coe} contrasts hidden states with and without visual input to quantify reliance on the language prior.
However, a model adapted by TBD still cannot recover visual evidence that the compressor has already discarded, and the per-sample score of Chain-of-Embedding does not indicate which tokens to keep.

Closest to V-Sense, explainability-guided compression~\cite{taskrelated} also distills output-dependent visual-token attribution into a lightweight selector.
Our work connects visual sensitivity to Blind Drift, demonstrating its value as a supervision signal for preserving visual contribution under compression.
Specifically, V-Sense distills the gradient magnitude of the log-likelihood of the full model's own answer with respect to per-token attention biases.
Our analyses and experiments show that this sensitivity-guided selection better preserves visual corrections and reduces the compression-induced shift of predictions and representations toward Blind (Secs.~\ref{sec:prelim} and~\ref{sec:experiments}).

\begin{figure*}[t]
    \centering
    \includegraphics[width=\linewidth]{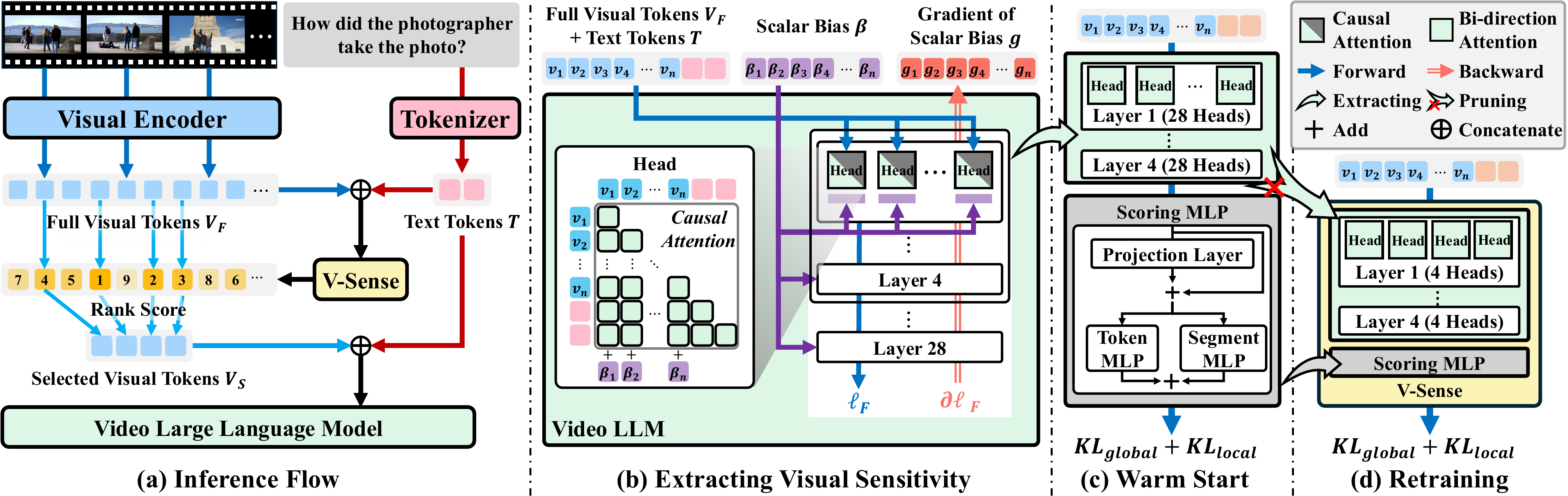}
\caption{%
\textbf{Overall framework of V-Sense.}
(a) Inference with V-Sense, where the selector retains important visual tokens for the frozen Video-LLM.
The training of V-Sense is illustrated in three stages:
(b) \textit{Visual Sensitivity Extraction} computes gradient-based token importance;
(c) \textit{Warm Start} distills global and local token rankings into pretrained decoder layers;
and (d) \textit{Head Pruning and Retraining} constructs and trains a lightweight selector from warm-started checkpoints.
}
    \label{fig:method}
\vspace{-3mm}
\end{figure*}

\section{Preliminaries}
\label{sec:prelim}

This section examines whether token compression preserves the visual contribution to Video-LLM predictions.
Fig.~\ref{fig:prelim}-(a) and (b) characterize Blind Drift systematically in the final answers and the intermediate layers, respectively.
Fig.~\ref{fig:prelim}-(c) proves whether the visual sensitivity of the full model's prediction can indicate which tokens to retain.

\paragraph{Visual token selection.}
Let $V{=}\{v_j\}_{j{=}1}^{N}$ denote the visual embeddings produced
by the vision encoder.
The full-video input to the language decoder is
$X_F{=}[T_{\mathrm{pre}},V,T_{\mathrm{post}}]$,
where $T_{\mathrm{pre}}$ and $T_{\mathrm{post}}$ are the text
embeddings before and after $V$.
Here, $T_{\mathrm{pre}}$ contains the system prompt,
and $T_{\mathrm{post}}$ contains the question and any answer options.

We denote the predictions for $X_F$ and for the text-only input
$X_B{=}[T_{\mathrm{pre}},T_{\mathrm{post}}]$
by $y_F$ (\emph{Full}) and $y_B$ (\emph{Blind}), respectively.
Given a retention ratio $\rho$, a selector retains
$K{=}\operatorname{round}(\rho N)$ of the $N$ visual embeddings.
Let $S\subseteq\{1,\ldots,N\}$ denote their indices and
$V_S{=}(v_j)_{j\in S}$ the retained embeddings in their original order.
The compressed decoder input is
$X_S{=}[T_{\mathrm{pre}},V_S,T_{\mathrm{post}}]$,
and its prediction is denoted by $y_S$.

\paragraph{Blind Drift.}
Fig.~\ref{fig:prelim}(a) and (b) analyze how representative compressors~\cite{ottvid,flashvid,fastvid} and random selection alter the predictions of Qwen2.5-VL-7B~\cite{qwen25vl} on the four-option questions of Video-MME~\cite{videomme}.
Questions are categorized as \emph{visual-dependent} when the Full and Blind predictions disagree ($y_F \neq y_B$) and as \emph{visual-independent} otherwise.
Although visual-dependent questions make up only 47\% of the benchmark, they account for about 71\% of the answers altered by compression in Fig.~\ref{fig:prelim}-(a).
Moreover, about 62\% of the altered answers on them revert to $y_B$, well above the 33\% expected from a uniform choice among the three remaining options.
These compressors follow nearly the same trend as random selection, indicating that their selection criteria do little to prevent this reversion.

Fig.~\ref{fig:prelim}-(b) examines whether this shift toward $y_B$ also appears in the intermediate layers by applying the logit lens~\cite{logitlens} to visual-dependent questions under OTT-Vid~\cite{ottvid}.
By applying the output head of the model to the hidden state of each decoder layer, we obtain probabilities over the four options.
Whether $y_F$ or $y_B$ is correct, the probability of $y_B$ rises and that of $y_F$ falls as fewer visual tokens are retained.
This logit-lens result is in line with Fig.~\ref{fig:teaser_b}, where the hidden states approach those of Blind at every layer.
The reversion of most altered answers to $y_B$ and the rising probability of $y_B$ in the intermediate layers demonstrate that Blind Drift diminishes the visual contribution of the Full model. Details are provided in Supplementary Materials.

\paragraph{Visual sensitivity.}
Fig.~\ref{fig:prelim}-(c) shows that selecting visual tokens by a gradient-based score preserves $y_F$ far more often than existing compressors and attention-based selection.
Unlike redundancy- and attention-based scores, this score directly quantifies how much $y_F$ depends on each visual token by perturbing the attention allocated to it.
Let $\beta{=}\{b_j\}_{j{=}1}^{N}$ denote scalar biases for the visual tokens.
Each $b_j$ is added to the pre-softmax attention score of every query attending to $v_j$, in all decoder layers and heads (Fig.~\ref{fig:method}-(b)).
Keeping the full-video prediction $y_F$ fixed, we define the self-prediction loss and its gradient with respect to each bias as
\begin{equation}
  \ell_F = -\log P(y_F \mid X_F; \beta),
  \label{eq:self-loss}
\end{equation}
\begin{equation}
  g_j = \left.\frac{\partial \ell_F}{\partial b_j}\right|_{\beta=0},
  \label{eq:sensitivity}
\end{equation}
where $P$ is the model's answer probability normalized over the candidate options. All $g_j$ are obtained with a single backward pass, without ground-truth answer labels or updates to the decoder weights or biases.
Fig.~\ref{fig:prelim}-(c) compares top-$K$ selection by $|g_{j}|$ with existing compressors, random selection, and attention-based selection, which ranks tokens by the attention from the last token averaged over all layers and heads~\cite{fastv,pyramiddrop}.
At 10\% retention, selection by the gradients preserves $y_S{=}y_F$ on visual-dependent questions about 14\% more often than these baselines on average and roughly halves drift to $y_S{=}y_B$.

\section{Method}
\label{sec:method}

Sec.~\ref{sec:prelim} shows that selecting visual tokens by their sensitivity $|g_j|$ preserves the Full prediction far more often than existing compressors. In this section we introduce V-Sense, a lightweight selector that learns to rank visual tokens by $|g_j|$ from the video and the question before decoding. The overall framework is described in Fig.~\ref{fig:method}.
The visual sensitivity is first extracted from the frozen Video-LLM as the distillation target (Sec.~\ref{sec:method_target}).
V-Sense is then warm-started from the early decoder layers of the Video-LLM and pruned to a few attention heads (Sec.~\ref{sec:method_warm}), and retrained (Sec.~\ref{sec:method_retrain}).

\subsection{Extracting Visual Sensitivity}
\label{sec:method_target}

Fig.~\ref{fig:method}-(b) illustrates how to compute visual sensitivity $|g_j|$ in Eq.~\eqref{eq:sensitivity}, which is precomputed once for each training question with the frozen Video-LLM.
The $N$ visual tokens, ordered by time, are divided into $M$ temporal segments $\{\mathcal{T}_t\}_{t=1}^{M}$, each containing $N/M$ tokens.
In the default 32-frame setting, $M{=}16$ matches the temporal grouping of the Qwen2.5-VL vision encoder.

To make the targets independent of each question's gradient scale, we map the ascending ranks of $|g_j|$ to standard normal quantiles.
These ranks are computed across all $N$ tokens to obtain the global quantiles $r$, and independently within each segment $\mathcal{T}_t$ to obtain the local quantiles $r^{(t)}$.
The corresponding global and local target distributions are
\begin{equation}
\begin{aligned}
  p &= \operatorname{softmax}(r/\tau), \\
  p^{(t)} &= \operatorname{softmax}(r^{(t)}/\tau),
\end{aligned}
\label{eq:vsense_teacher_ranking}
\end{equation}
where $\tau{=}0.5$ is a temperature.
The global target $p$ supervises the token ranking over the whole video, and the local targets $p^{(t)}$ supervise the ranking within each segment.

\subsection{Warm Start}
\label{sec:method_warm}

V-Sense is initialized from the first four decoder layers of the Video-LLM and keeps the original multi-modal rotary positions like in Fig.~\ref{fig:method}-(c).
Since these decoder layers are causal, visual tokens cannot attend to the question in $T_{\mathrm{post}}$.
To strengthen the layers' role as a selector, the causal attention is replaced with bidirectional attention so that each visual token attends to the question and the whole video.

Let $h_j$ denote the output state of $v_j$ from the last layer.
Following CaCoVID~\cite{cacovid}, two scoring MLPs are attached on top of these layers, one scoring each token and the other scoring each segment from its mean state:
\begin{equation}
\begin{aligned}
  \bar{h}_t &= \frac{1}{|\mathcal{T}_t|}\sum_{k\in\mathcal{T}_t} h_k,\\
  s_j &= \mathrm{MLP}_{\mathrm{Tok}}(h_j) + \mathrm{MLP}_{\mathrm{Seg}}(\bar{h}_{t(j)}),
\end{aligned}
\label{eq:vsense_selector_scoring}
\end{equation}
where $t(j)$ is the segment containing $v_j$.
Applying a softmax to the scores $s_j$ across all $N$ tokens and within each segment gives the global and local student distributions $q$ and $q^{(t)}$, and the training loss is
\begin{equation}
\begin{aligned}
  \mathcal{L} &= \mathcal{L}_{\mathrm{global}} + \mathcal{L}_{\mathrm{local}},\\
  \mathcal{L}_{\mathrm{global}} &= \frac{1}{2}\,\mathrm{KL}\bigl(p\,\big\|\,q\bigr),\\
  \mathcal{L}_{\mathrm{local}} &= \frac{1}{2M}\sum_{t=1}^{M} \mathrm{KL}\bigl(p^{(t)}\,\big\|\,q^{(t)}\bigr).
\end{aligned}
\label{eq:vsense_scoring_distillation}
\end{equation}
Before pruning, the four decoder layers and the scoring MLPs are trained with $\mathcal{L}$, keeping all attention heads and feed-forward networks.
This stage adapts the pretrained layers to bidirectional attention and to the target.

Each attention head of the warm-started selector is then ablated in turn on 100 held-out unseen samples.
Its importance is measured by how much the ablation reduces the overlap between the top 20\% of tokens under $s_j$ and the top 20\% under $|g_j|$.
In each layer, the four most important heads (default) are retained, and the feed-forward network is discarded.
The pruned selector thus consists of four attention layers with four heads each, followed by the same scoring MLPs.

\subsection{Retraining}
\label{sec:method_retrain}
Initialized with the warm-started weights with head pruning, V-Sense is trained again with $\mathcal{L}$ in Eq.~\eqref{eq:vsense_scoring_distillation}.
The Video-LLM stays frozen throughout training shown in Fig.~\ref{fig:method}-(d).

\subsection{Inference}
\label{sec:method_infer}

Given a retention ratio $\rho$, V-Sense scores all visual tokens in a single forward pass, without gradients or attention maps from the Video-LLM.
The budget $K$ is split evenly over the $M$ segments, and the highest-scoring tokens in each segment form the retained set $S$.

\begin{table*}[t]
\centering
\vspace{-0.5mm}
\caption{
\textbf{Comparison of SOTA methods across Video QA benchmarks.}
In addition to accuracy, we report Full preservation (Preserve) and Blind regression (Reg.).
Within each retention ratio, the best and second-best results among compression methods are marked in \textbf{bold} and \underline{underlined}, respectively.
$*$ and $**$ indicate that 32 and 64 frames are used, respectively.
}
\label{tab:quantitative1}

\begingroup
\small
\setlength{\tabcolsep}{3.0pt}
\renewcommand{\arraystretch}{1.1}

\resizebox{\textwidth}{!}{%
\begin{tabular}{@{}llc*{4}{>{\columncolor{black!6}}ccc}@{}}

\toprule

& & &
\multicolumn{3}{c}{MVBench$^{*}$~\cite{mvbench}}&
\multicolumn{3}{c}{Video-MME$^{*}$~\cite{videomme}}&
\multicolumn{3}{c}{LVB$^{**}$~\cite{longvideobench}}&
\multicolumn{3}{c}{MLVU$^{**}$~\cite{mlvu}} \\
\cmidrule(lr){4-6}
\cmidrule(lr){7-9}
\cmidrule(lr){10-12}
\cmidrule(lr){13-15}

Method & Venue & Ret.
& \textbf{Acc.}$\uparrow$ & Preserve$\uparrow$ & Reg.$\downarrow$
& \textbf{Acc.}$\uparrow$ & Preserve$\uparrow$ & Reg.$\downarrow$
& \textbf{Acc.}$\uparrow$ & Preserve$\uparrow$ & Reg.$\downarrow$
& \textbf{Acc.}$\uparrow$ & Preserve$\uparrow$ & Reg.$\downarrow$ \\
\midrule

Full & -- & 100\%
& 68.23 & 100.00 & 0.00
& 61.30 & 100.00 & 0.00
& 60.36 & 100.00 & 0.00
& 63.69 & 100.00 & 0.00 \\

Blind & -- & 0\%
& 30.83 & 0.00 & 100.00
& 41.00 & 0.00 & 100.00
& 38.97 & 0.00 & 100.00
& 39.17 & 0.00 & 100.00 \\

\midrule

HoliTom~\cite{holitom} & NeurIPS'25 & 30\%
& 66.93 & 90.62 & 3.71
& \underline{60.48} & \underline{85.12} & \underline{8.55}
& 58.56 & 81.90 & 8.27
& 61.44 & 86.71 & 7.05 \\

FastVID~\cite{fastvid} & NeurIPS'25 & 30\%
& 65.88 & 85.33 & 5.98
& 58.52 & 79.10 & 12.83
& 58.94 & 75.82 & 11.54
& 61.08 & 83.68 & 8.12 \\

FlashVID~\cite{flashvid} & ICLR'26 & 30\%
& \underline{67.60} & 90.58 & 3.51
& 59.89 & 84.88 & 9.18
& 58.94 & 83.31 & \underline{7.80}
& \underline{62.00} & 87.07 & 7.05 \\

UniComp~\cite{unicomp} & CVPR'26 & 30\%
& 66.75 & 89.58 & 4.17
& 59.93 & 83.85 & 9.03
& \underline{60.13} & 83.46 & 8.27
& 61.49 & \underline{87.33} & \underline{6.51} \\

OTT-Vid~\cite{ottvid} & arXiv'26 & 30\%
& 67.50 & \textbf{91.62} & \underline{3.13}
& 59.78 & 84.40 & 9.50
& 59.24 & \underline{83.78} & 8.11
& 61.62 & 86.98 & 6.78 \\

\textbf{Ours} & -- & 30\%
& \textbf{67.68} & \underline{91.51} & \textbf{2.92}
& \textbf{60.70} & \textbf{88.32} & \textbf{6.95}
& \textbf{60.21} & \textbf{87.21} & \textbf{6.24}
& \textbf{62.58} & \textbf{90.90} & \textbf{5.08} \\

\midrule

HoliTom~\cite{holitom} & NeurIPS'25 & 20\%
& \underline{66.85} & 88.46 & \underline{4.40}
& 59.00 & 79.49 & 12.27
& 57.82 & 76.76 & 12.48
& 60.81 & 82.96 & 9.55 \\

FastVID~\cite{fastvid} & NeurIPS'25 & 20\%
& 65.93 & 84.10 & 6.60
& 56.78 & 74.03 & 15.99
& 58.56 & 73.95 & 13.42
& 60.27 & 81.53 & 9.81 \\

FlashVID~\cite{flashvid} & ICLR'26 & 20\%
& 66.83 & 88.34 & 4.75
& \underline{59.19} & \underline{81.87} & \underline{10.53}
& 58.41 & 79.25 & \underline{9.36}
& \underline{61.92} & 84.48 & 8.56 \\

UniComp~\cite{unicomp} & CVPR'26 & 20\%
& 65.95 & 86.18 & 5.56
& \underline{59.19} & 79.65 & 12.19
& \underline{59.09} & 76.76 & 12.32
& 60.40 & 82.25 & 9.01 \\

OTT-Vid~\cite{ottvid} & arXiv'26 & 20\%
& 66.65 & \underline{88.50} & 4.59
& 59.15 & 79.49 & 12.59
& 58.41 & \underline{79.41} & 11.08
& 61.18 & \underline{85.01} & \underline{7.85} \\

\textbf{Ours} & -- & 20\%
& \textbf{67.58} & \textbf{89.12} & \textbf{3.88}
& \textbf{60.56} & \textbf{85.48} & \textbf{8.37}
& \textbf{59.54} & \textbf{82.68} & \textbf{8.74}
& \textbf{62.02} & \textbf{86.80} & \textbf{7.31} \\

\midrule

HoliTom~\cite{holitom} & NeurIPS'25 & 10\%
& \underline{65.28} & 82.90 & 7.53
& 56.89 & 72.52 & 17.66
& 57.14 & 70.51 & 16.22
& 59.62 & 77.07 & 12.58 \\

FastVID~\cite{fastvid} & NeurIPS'25 & 10\%
& 64.43 & 80.28 & 8.91
& 55.41 & 65.64 & 22.88
& 56.92 & 67.55 & 17.00
& 58.26 & 76.18 & 13.11 \\

FlashVID~\cite{flashvid} & ICLR'26 & 10\%
& 64.50 & 82.71 & 7.14
& \underline{57.48} & 71.65 & 18.53
& 57.07 & \underline{72.70} & \underline{15.29}
& \underline{59.98} & 78.32 & 12.04 \\

UniComp~\cite{unicomp} & CVPR'26 & 10\%
& 63.18 & 78.35 & 8.76
& 56.41 & 71.18 & 17.50
& \underline{57.52} & 70.05 & 16.22
& 58.06 & 73.06 & 15.17 \\

OTT-Vid~\cite{ottvid} & arXiv'26 & 10\%
& 65.15 & \underline{83.83} & \underline{7.02}
& \underline{57.48} & \underline{73.32} & \underline{16.63}
& 57.37 & 72.54 & 15.91
& 59.64 & \underline{79.48} & \underline{11.86} \\

\textbf{Ours} & -- & 10\%
& \textbf{65.75} & \textbf{84.74} & \textbf{6.19}
& \textbf{59.89} & \textbf{79.64} & \textbf{12.23}
& \textbf{58.19} & \textbf{75.82} & \textbf{12.64}
& \textbf{61.01} & \textbf{81.45} & \textbf{9.19} \\

\bottomrule
\end{tabular}%
}
\endgroup
\end{table*}

\begin{table*}[t]
\centering
\begin{minipage}[t]{0.35\textwidth}
\vspace*{0pt}
\centering

\raisebox{1mm}[\height][\depth]{%
    \includegraphics[
        width=\linewidth,
        draft=false
    ]{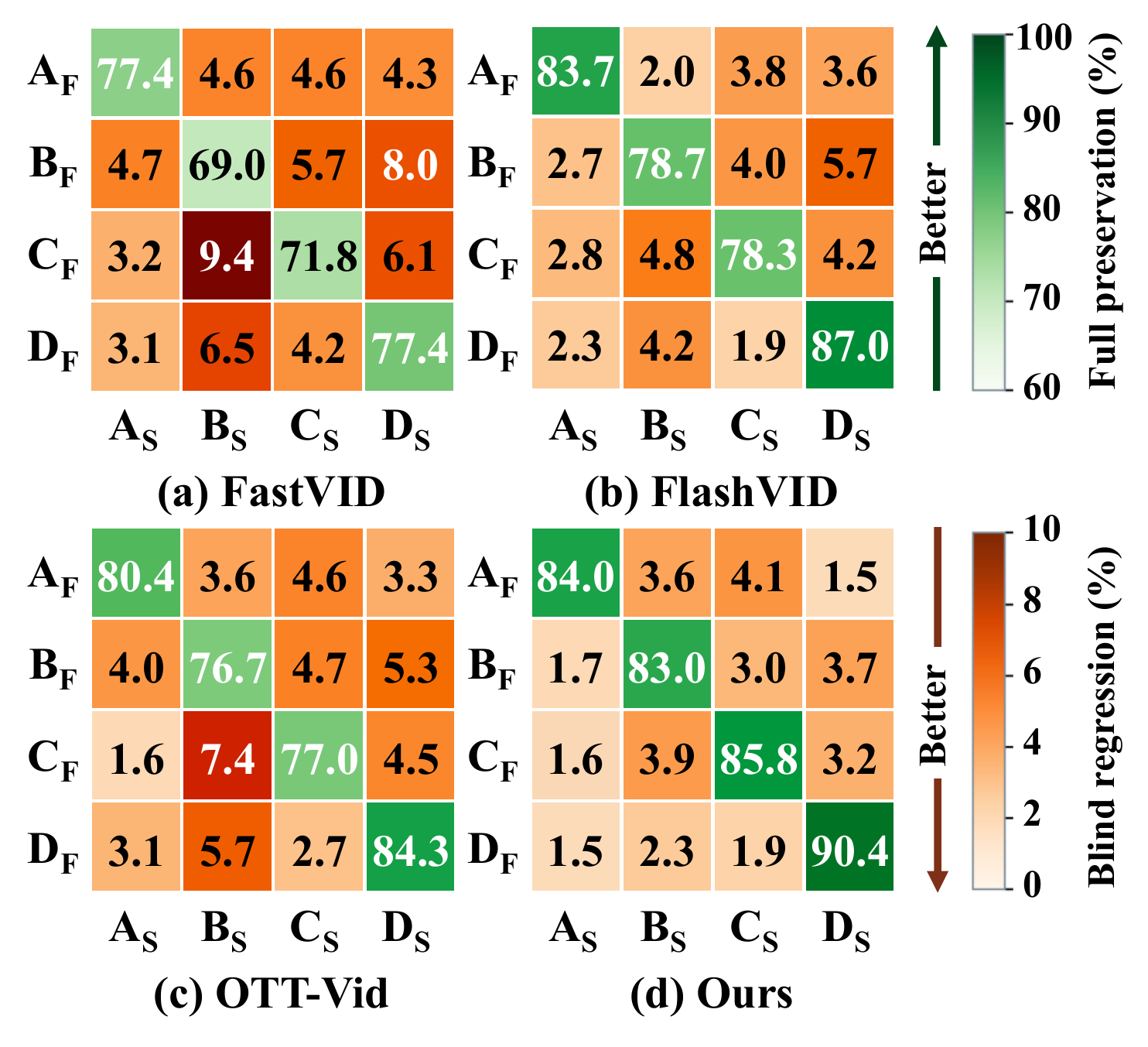}%
}
\par\vspace{-3mm}

\end{minipage}%
\hfill%
\begin{minipage}[t]{0.64\textwidth}
\vspace{0pt}
\centering

\captionof{table}{%
\textbf{Comparative evaluation on MustSee benchmarks}.
Within each retention ratio, the best and
second-best results among compression methods
are marked in \textbf{bold} and \underline{underlined},
respectively. $*$ and $**$ indicate that 32 and 64 frames
are used, respectively.
}
\label{tab:mustsee}

\begingroup
\small
\renewcommand{\arraystretch}{1.05}
\setlength{\tabcolsep}{4pt}

\resizebox{\linewidth}{!}{%
\begin{tabular}{@{}l@{\hspace{8pt}}c@{\hspace{8pt}}c@{\hspace{8pt}}c@{\hspace{8pt}}c@{}}
\toprule
& {\footnotesize MVBench(MustSee)$^{*}$}
& {\footnotesize Video-MME(MustSee)$^{*}$}
& {\footnotesize LVB(MustSee)$^{**}$}
& {\footnotesize MLVU(MustSee)$^{**}$} \\
\cmidrule(lr){2-2}
\cmidrule(lr){3-3}
\cmidrule(lr){4-4}
\cmidrule(lr){5-5}

Method
& 10\% / 20\% / 30\%
& 10\% / 20\% / 30\%
& 10\% / 20\% / 30\%
& 10\% / 20\% / 30\% \\
\midrule

HoliTom~\cite{holitom}
& 70.70 / 73.23 / 73.28
& 57.61 / 62.73 / 64.31
& 57.62 / 60.21 / 61.24
& \underline{62.45} / 64.75 / \underline{66.25} \\

FastVID~\cite{fastvid}
& 70.65 / 72.74 / 72.47
& 55.30 / 58.71 / 62.12
& 57.88 / \underline{61.50} / 61.24
& 59.87 / 63.70 / 64.65 \\

FlashVID~\cite{flashvid}
& 71.08 / 73.06 / 73.71
& \underline{59.07} / \underline{63.70} / \underline{64.43}
& \underline{59.17} / 60.21 / 60.72
& 61.54 / \underline{65.10} / 66.13 \\

UniComp~\cite{unicomp}
& 69.35 / 72.42 / 73.44
& 57.37 / 62.00 / 63.82
& 57.62 / \underline{61.50} / \underline{63.57}
& 58.20 / 64.64 / 66.11 \\

OTT-Vid~\cite{ottvid}
& \underline{71.24} / \underline{73.49} / \underline{74.09}
& \underline{59.07} / 62.48 / 63.95
& 57.11 / 59.95 / 61.76
& 61.76 / 64.70 / 65.89 \\

\textbf{Ours}
& \textbf{72.10} / \textbf{74.62} / \textbf{75.11}
& \textbf{63.46} / \textbf{65.04} / \textbf{65.65}
& \textbf{60.21} / \textbf{63.31} / \textbf{64.08}
& \textbf{64.78} / \textbf{66.73} / \textbf{68.44} \\

\bottomrule
\end{tabular}%
}
\par
\endgroup
\end{minipage}%
\par\vspace{-0mm}
\captionsetup{justification=raggedright, singlelinecheck=false}
\captionof{figure}{
\textbf{Confusion Matrix of Full Preserve and Blind regression}. Rows give $y_F$ and columns give $y_S$ on the visual-dependent questions of Video-MME at 20\% retention. Diagonal entries are Full preservation and off-diagonal entries are Blind regression.}
\label{fig:preserve_regression}
\end{table*}

\begin{table}[t]
\centering
\caption{
\textbf{Cross-backbone comparison on LLaVA-Video-7B}. Within each retention ratio, the best and
second-best results among compression methods
are marked in \textbf{bold} and \underline{underlined}.
}

\label{tab:llava_quantitative}

\begingroup
\scriptsize
\setlength{\tabcolsep}{2.4pt}
\renewcommand{\arraystretch}{1.08}

\resizebox{\columnwidth}{!}{%
\begin{tabular}{@{}lc*{2}{>{\columncolor{black!6}}ccc}@{}}
\toprule
& & \multicolumn{3}{c}{MVBench}
& \multicolumn{3}{c}{Video-MME} \\
\cmidrule(lr){3-5}
\cmidrule(lr){6-8}

Method & Ret.
& Acc.$\uparrow$ & Preserve$\uparrow$ & Reg.$\downarrow$
& Acc.$\uparrow$ & Preserve$\uparrow$ & Reg.$\downarrow$ \\
\midrule

Full & 100\%
& 61.63 & 100.00 & 0.00
& 62.52 & 100.00 & 0.00 \\

Blind & 0\%
& 39.75 & 0.00 & 100.00
& 42.52 & 0.00 & 100.00 \\

\midrule
HoliTom & 20\%
& 60.18 & 78.54 & 13.63
& 60.37 & 76.92 & 14.48 \\

FastVID & 20\%
& \underline{60.85} & \underline{82.26} & \underline{11.74}
& \underline{60.44} & \underline{77.77} & \underline{14.22} \\

FlashVID & 20\%
& 58.93 & 76.22 & 15.90
& 60.19 & 73.17 & 18.57 \\

UniComp & 20\%
& 56.13 & 65.54 & 22.67
& 58.74 & 70.70 & 19.93 \\

OTT-Vid & 20\%
& 59.90 & 77.48 & 14.98
& 60.00 & 77.43 & 15.16 \\

\textbf{Ours} & 20\%
& \textbf{61.00} & \textbf{83.08} & \textbf{10.15}
& \textbf{61.81} & \textbf{83.39} & \textbf{10.31} \\

\midrule
HoliTom & 10\%
& 58.23 & 72.89 & 17.69
& \underline{59.26} & \underline{69.68} & 20.78 \\

FastVID & 10\%
& \textbf{59.80} & \underline{74.87} & \underline{16.92}
& 58.78 & 69.59 & \underline{20.53} \\

FlashVID & 10\%
& 57.68 & 70.61 & 19.48
& 58.22 & 66.01 & 23.34 \\

UniComp & 10\%
& 55.35 & 61.62 & 26.20
& 57.41 & 64.57 & 23.59 \\

OTT-Vid & 10\%
& 58.25 & 69.70 & 20.40
& 58.19 & 68.06 & 21.72 \\

\textbf{Ours} & 10\%
& \underline{59.70} & \textbf{77.04} & \textbf{14.55}
& \textbf{61.33} & \textbf{77.94} & \textbf{14.65} \\

\bottomrule
\end{tabular}%
}
\endgroup
\vspace{-2mm}
\end{table}

\section{Experiments}
\label{sec:experiments}
\subsection{Experimental Setup}
\paragraph{Benchmarks.}
We evaluate on four video QA benchmarks, MVBench~\cite{mvbench}, Video-MME~\cite{videomme} (without subtitles), LongVideoBench (LVB)~\cite{longvideobench}, and MLVU~\cite{mlvu}, using 32 frames for MVBench and Video-MME and 64 frames for the longer LVB and MLVU.
For temporal grounding, we use Charades-TL and ActivityNet-TL released by TimeLens~\cite{timelens}, and follow its evaluation protocol, which samples videos at 2 fps and reports mIoU.
Unless otherwise stated, the backbone is Qwen2.5-VL-7B~\cite{qwen25vl}, and LLaVA-Video-7B~\cite{llavavideo} is additionally used to test generalization across backbones.

\paragraph{MustSee.}
To evaluate compression on questions that require video, we construct MustSee from the four video QA benchmarks in Tab.~\ref{tab:quantitative1}, following prior benchmark audits~\cite{mmstar,videooasis}.
A proprietary MLLM, gpt-6-luna~\cite{gpt6luna}, answers each question once from the text alone and once with video frames, and MustSee retains only the questions it answers incorrectly without the video but correctly with it.
To verify MustSee, we conduct additional analysis experiments and discussion in Supplementary Materials.

\paragraph{Baselines.}
We compare V-Sense with recent state-of-the-art compressors, HoliTom~\cite{holitom}, FastVID~\cite{fastvid}, FlashVID~\cite{flashvid}, UniComp~\cite{unicomp}, and OTT-Vid~\cite{ottvid}, all reproduced on the same backbone with identical inputs and retention ratios.

\paragraph{Implementation details.}
By default, V-Sense operates on 32-frame inputs and has four layers with four attention heads each (about 43M parameters), warm-started from the first four decoder layers of the Video-LLM.
It is trained on 30k multiple-choice questions from Video-R1~\cite{videor1} using AdamW~\cite{adamw} with a batch size of 32 for two epochs.

Following CaCoVID~\cite{cacovid}, these questions are limited to those that Qwen2.5-VL-7B answers incorrectly without video, the only step that uses ground-truth labels.
The teacher distributions are precomputed once from the Full model's own predictions, making the distillation target label-free.
Optimization then relies only on distillation losses, without reinforcement learning or updates to the Video-LLM.
Including the teacher computation, training takes less than a day on two NVIDIA RTX PRO 6000 GPUs, which are also used for the analyses and the efficiency measurement.
A single checkpoint serves all retention ratios.
For the long-video benchmarks, LVB, MLVU, and ActivityNet-TL, the same recipe is applied to 64-frame inputs.
All benchmark results are obtained on NVIDIA RTX A6000 GPUs.

\begin{table}[t]
\centering
\caption{%
    \textbf{Temporal grounding performance under visual token compression.}
    Comparison on Charades-TL and ActivityNet-TL~\cite{timelens} using Qwen2.5-VL-7B, measured by mIoU (\%).
}
\label{tab:vtg_preservation}

\begingroup
\footnotesize
\setlength{\tabcolsep}{.006\columnwidth}
\renewcommand{\arraystretch}{1.08}

\newcommand{\vtgyes}{\textcolor{green!55!black}{\ding{51}}}
\newcommand{\vtgno}{\textcolor{red!70!black}{\ding{55}}}

\begin{tabular}{@{}
    >{\raggedright\arraybackslash}p{.204\columnwidth}
    >{\centering\arraybackslash}p{.086\columnwidth}
    >{\centering\arraybackslash}p{.09\columnwidth}
    *{2}{>{\centering\arraybackslash}p{.13\columnwidth}}
    *{2}{>{\centering\arraybackslash}p{.144\columnwidth}}
    @{}
}
\toprule
\multirow{2}{*}{Method}
& \multirow{2}{*}{Query}
& \multirow{2}{*}{\scriptsize Size}
& \multicolumn{2}{c}{\scriptsize Charades-TL (mIoU$\uparrow$)}
& \multicolumn{2}{c@{}}{\scriptsize ActivityNet-TL (mIoU$\uparrow$)} \\
\cmidrule(lr){4-5}
\cmidrule(l){6-7}

& & & {\scriptsize Ret.\ 10\%}
      & {\scriptsize Ret.\ 20\%}
      & {\scriptsize Ret.\ 10\%}
      & {\scriptsize Ret.\ 20\%} \\
\midrule

Full & -- & --
& \multicolumn{2}{c}{36.90}
& \multicolumn{2}{c@{}}{32.12} \\
\midrule

OTT-Vid & \vtgno & --
& 30.60 & 35.54
& 16.84 & \underline{22.32} \\

UniComp & \vtgno & --
& 30.13 & 35.09
& 14.87 & 20.86 \\
\midrule

\multicolumn{7}{@{}l}{\textit{LLM Attention Selector}}\\[-1pt]
\hspace*{2pt} Dytok~\cite{dytok}
& \vtgyes & 3B
& \underline{31.57} & 35.25
& \underline{16.88} & 21.68 \\
\midrule

\multicolumn{7}{@{}l}{\textit{Gradient Distilled Selector}}\\[-1pt]
\hspace*{3pt} \textbf{Ours}-\scriptsize Causal
& \vtgno & .04B
& 30.61 & \underline{36.52}
& 14.34 & 21.92 \\

\hspace*{3pt} \textbf{Ours}
& \vtgyes & .04B
& \textbf{31.62} & \textbf{37.10}
& \textbf{17.62} & \textbf{24.17} \\

\bottomrule
\end{tabular}
\endgroup
\vspace{-1mm}
\end{table}

\subsection{Quantitative Comparison}

Tab.~\ref{tab:quantitative1} compares V-Sense with recent compressors on four video QA benchmarks at 30\%, 20\%, and 10\% retention.
Since accuracy alone can hide changed answers in compressed models~\cite{flips}, Blind Drift is measured directly by Full \emph{preservation} and \emph{Blind regression}, the rates of $y_S{=}y_F$ and $y_S{=}y_B$ on visual-dependent questions ($y_F{\neq} y_B$).
V-Sense achieves the best accuracy on every benchmark and retention ratio, with the largest margin of 2.4 points on Video-MME at 10\% retention.
It also yields the lowest Blind regression in every setting and the highest preservation in all but one.
This accuracy lead holds even though the low regression forgoes part of the gains that reverting to $y_B$ brings on questions that only Blind answers correctly.
At 30\% retention, where the accuracy lead is marginal, V-Sense still exceeds every baseline in preservation by more than 3\,pp on Video-MME, LVB, and MLVU.

\begin{table}[t]
\centering
\caption{%
    \textbf{Ablation study of selector design choices.}
    Effects of selector depth, head count, and warm-start on Video-MME (MustSee). Gray columns indicate the default configuration.
}
\label{tab:ablation}

\begingroup
\small
\setlength{\tabcolsep}{2.8pt}
\renewcommand{\arraystretch}{1.12}

\newcommand{\vtgyes}{\textcolor{green!55!black}{\ding{51}}}
\newcommand{\vtgno}{\textcolor{red!70!black}{\ding{55}}}

\newcommand{\defhead}[1]{%
    \shortstack[c]{#1\\[-1pt]{\scriptsize (default)}}%
}
\newcommand{\althead}[1]{%
    \shortstack[c]{#1\\[-1pt]{\scriptsize\vphantom{(default)}}}%
}

\resizebox{\columnwidth}{!}{%
\begin{tabular}{@{}l
    c >{\columncolor{black!6}}c c |
    >{\columncolor{black!6}}c c c |
    >{\columncolor{black!6}[1.5pt][1.5pt]}c c
    @{}}
\toprule

 & \multicolumn{3}{c|}{Layers {\scriptsize (4 heads)}}
 & \multicolumn{3}{c|}{Heads {\scriptsize (4 layers)}}
 & \multicolumn{2}{c}{Warm-start} \\
\cmidrule(lr){2-4}
\cmidrule(lr){5-7}
\cmidrule(l){8-9}

 & \althead{\#1}
 & \defhead{\#4}
 & \althead{\#8}
 & \defhead{\#4}
 & \althead{\#8}
 & \althead{\#16}
 & \defhead{\vtgyes}
 & \althead{\vtgno} \\
\midrule

Params (B)
 & {\scriptsize .02B}
 & {\scriptsize .04B}
 & {\scriptsize .07B}
 & {\scriptsize .04B}
 & {\scriptsize .06B}
 & {\scriptsize .09B}
 & {\scriptsize .04B}
 & {\scriptsize .04B} \\

Ret. 10\%
 & 58.10
 & \textbf{63.46}
 & 62.61
 & 63.46
 & 63.58
 & \textbf{63.82}
 & \textbf{63.46}
 & 61.88 \\

Ret. 20\%
 & 62.61
 & 65.04
 & \textbf{65.41}
 & 65.04
 & 64.68
 & \textbf{65.53}
 & \textbf{65.04}
 & 64.43 \\

\bottomrule
\end{tabular}%
}
\endgroup
\vspace{-1mm}
\end{table}

\begin{figure}[t]
    \centering
    \includegraphics[
        width=\linewidth
    ]{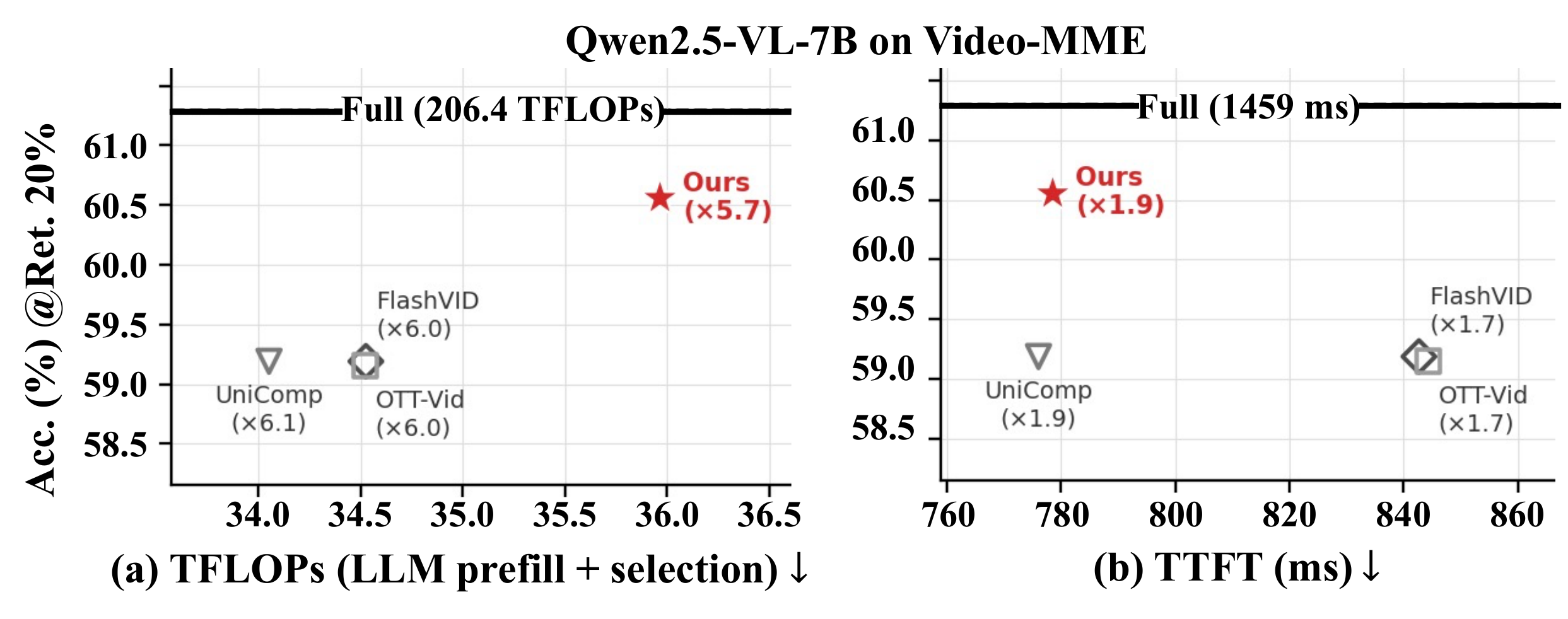}

      \caption{\textbf{Accuracy versus computational cost}. (a) TFLOPs of the LLM prefill and compression. (b) Time To First Token (TTFT).}
    \label{fig:flops}
\vspace{-1mm}
\end{figure}

Fig.~\ref{fig:preserve_regression} breaks down the compressed predictions on the visual-dependent questions of Video-MME at 20\% retention according to the Full prediction.
Its diagonal and off-diagonal entries correspond to preservation and Blind regression, respectively.
Compared with previous models, V-Sense shows a clearly higher diagonal in every row and markedly lower off-diagonal entries overall.

\begin{figure*}[t]

    \centering
    \includegraphics[width=\linewidth]{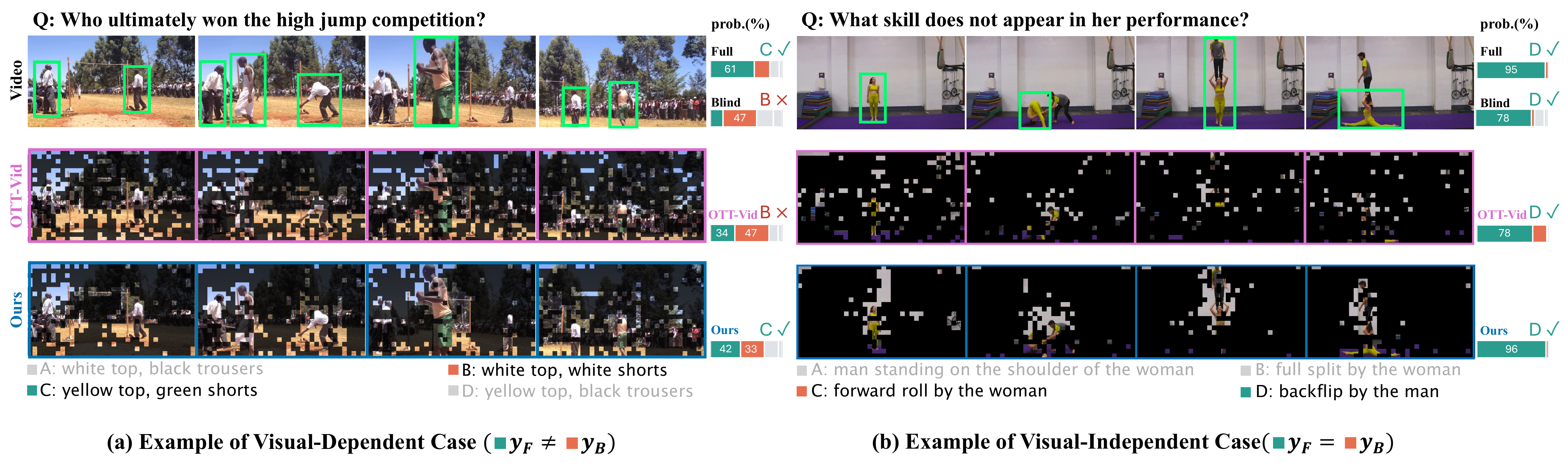}
    \vspace{-7mm}
    \caption{%
    \textbf{Visualization of token compression results for V-Sense and OTT-Vid.}
    (a) A case with contrasting compressed outcomes, where V-Sense preserves the Full answer while OTT-Vid fails after compression.
    (b) A case where both methods remain correct after compression.
    (a) and (b) use 30\% and 10\% token retention, respectively.
    }
    \vspace{-5mm}
    \label{fig:qualitative1}
\end{figure*}

Tab.~\ref{tab:mustsee} reports results on MustSee, which provides a more faithful evaluation of visual token compression.
The accuracy lead of V-Sense, often marginal in Tab.~\ref{tab:quantitative1}, becomes clearly visible on MustSee.
V-Sense achieves the best accuracy in every setting, with the largest margin of 4.4 points on Video-MME at 10\% retention.

Tab.~\ref{tab:llava_quantitative} repeats the comparison on LLaVA-Video-7B~\cite{llavavideo}, for which V-Sense is distilled with the same recipe and training questions.
V-Sense again achieves the highest preservation and the lowest Blind regression in every setting, as well as the best accuracy in all but one.

Fig.~\ref{fig:flops} compares accuracy and cost on Video-MME at 20\% retention.
V-Sense requires slightly more FLOPs than training-free compressors, but its selector consists only of four lightweight attention layers which run as dense matrix operations on the GPU.
In contrast, these compressors involve latency-inducing steps such as iterative optimal-transport matching~\cite{ottvid} and tree-based merging~\cite{flashvid}, which take longer despite fewer FLOPs.
Consequently, V-Sense matches the TTFT of the fastest baseline with clearly higher accuracy.

\begin{figure}[t]
    \centering
      \includegraphics[width=\linewidth]{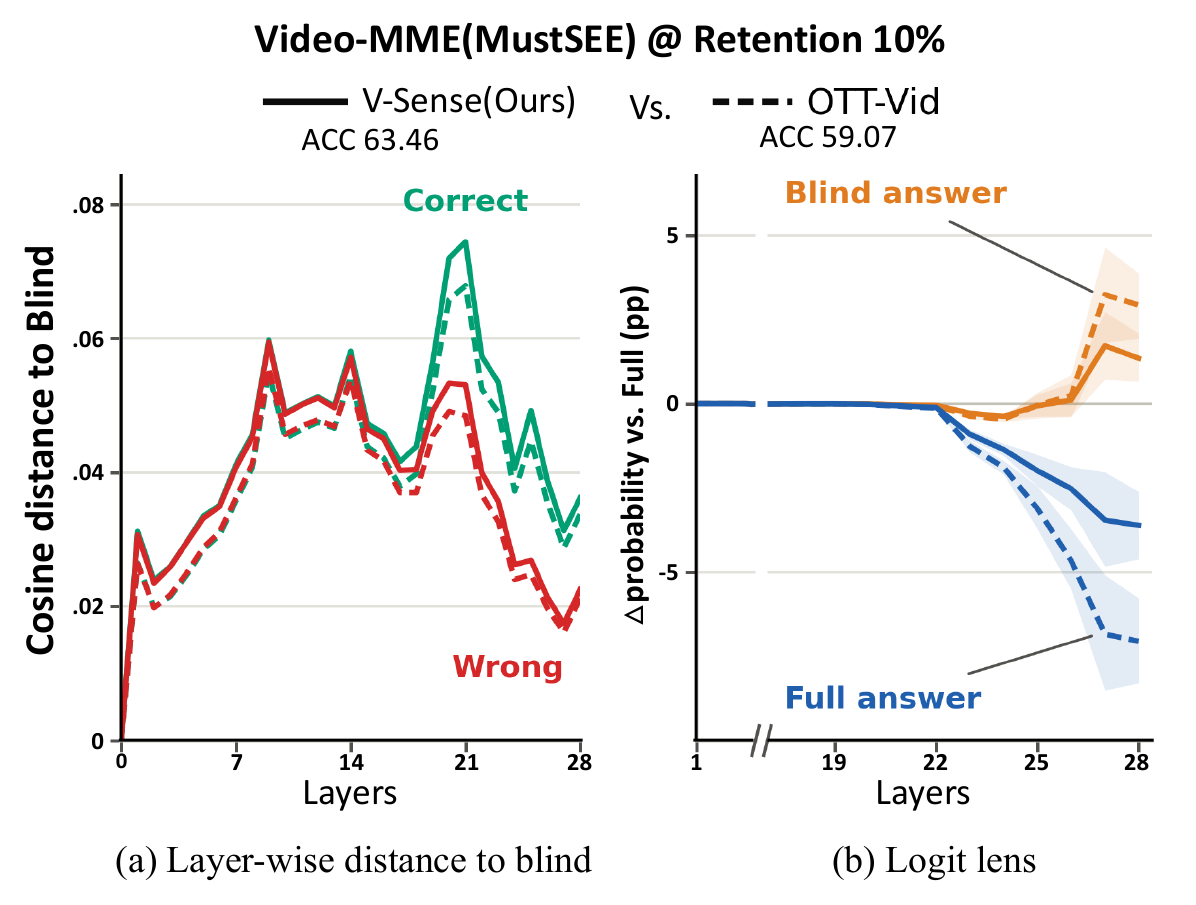}
    \vspace{-6mm}
    \caption{
    \textbf{Representation comparison of V-Sense and OTT-Vid.}
    (a) Layer-wise distance between the last-text-token representations of compressed inputs and Blind for each method.
    (b) Layer-wise logit lens analysis of the probabilities assigned to the Full and Blind prediction for each method.
    }
    \label{fig:qualitative2}
    \vspace{-6mm}
\end{figure}

\subsection{Ablation Study}

\paragraph{Temporal grounding and query awareness.}
We further evaluate temporal grounding, where the text alone offers little help in localizing an event.
Tab.~\ref{tab:vtg_preservation} compares V-Sense with training-free compressors and DyToK~\cite{dytok}, a query-aware selector guided by the LLM attention of an auxiliary model.
For a fair comparison, we reproduce DyToK on Qwen2.5-VL-7B with Qwen2.5-VL-3B as its auxiliary model.
V-Sense achieves the best mIoU in every setting and outperforms DyToK by up to 2.5 mIoU on ActivityNet-TL at 20\% retention, with a selector far smaller than the 3B auxiliary model.
Its causal variant, in which visual tokens attend to neither the question nor later frames, consistently falls behind, showing that bidirectional attention over the question and the whole video benefits token selection.

\paragraph{Selector design.}
Tab.~\ref{tab:ablation} ablates the selector design on the Video-MME (MustSee).
Warm-starting the selector is crucial: removing it lowers accuracy by 1.6 points at 10\% retention at the same parameter count.
A single layer is clearly insufficient, whereas more layers or heads beyond the default yield marginal or no gains at a higher cost, so the default is chosen to balance accuracy and computation.

\subsection{Qualitative Comparison}

Fig.~\ref{fig:qualitative1} shows two Video-MME examples where V-Sense resists Blind Drift. In both examples, V-Sense retains the key visual tokens far better than OTT-Vid.
In Fig.~\ref{fig:qualitative1}(a), where only Full answers correctly, compression lowers the probability of $y_F$ and raises that of $y_B$ under both methods.
OTT-Vid consequently reverts to the Blind answer, whereas V-Sense still ranks $y_F$ first.
In Fig.~\ref{fig:qualitative1}-(b), where Full and Blind both answer correctly, both compressors also produce the correct answer.
However, OTT-Vid lowers the probability of $y_F$ from 95\% to 78\%, close to that of Blind, whereas V-Sense preserves $y_S$ similar to $y_F$.
More examples and details are provided in Supplementary Materials.

Following the analyses in Fig.~\ref{fig:teaser_b} and Fig.~\ref{fig:prelim}-(b), we further examine Blind Drift on Video-MME (MustSee) at 10\% token retention, as shown in Fig.~\ref{fig:qualitative2}.
Under V-Sense, the hidden states stay farther from those of Blind than under OTT-Vid across layers, for both correct and wrong predictions in Fig.~\ref{fig:qualitative2}-(a).
The logit lens likewise shows that V-Sense roughly halves both the rise in the probability of the Blind answer and the drop in that of the Full answer (Fig.~\ref{fig:qualitative2}-(b)). Together, these results demonstrate that V-Sense reduces Blind Drift by preserving both visual representations and the Full model's predictions under compression.

\section{Conclusion}

We identified \textbf{Blind Drift}, a compression-induced shift in Video-LLM representations and predictions toward those obtained without video input.
To mitigate this phenomenon, we proposed \textbf{V-Sense}, a lightweight, question-aware selector that distills gradient-based visual sensitivity from the frozen full model to retain tokens supporting its predictions.
Experiments demonstrate that V-Sense improves Full-answer preservation and reduces Blind regression. Our findings highlight that effective visual token compression should preserve not only answer accuracy but also the contribution of visual evidence to the original predictions.

\clearpage
\pdfbookmark[1]{References}{references}
\begingroup
\small
\setlength{\baselineskip}{10.4pt}
\bibliographystyle{ieeenat_fullname}
\bibliography{main}
\endgroup

\end{document}